\documentclass[pdflatex,sn-mathphys-num]{sn-jnl}
\usepackage{graphicx}%
\graphicspath{{Figures/}}
\usepackage{multirow}%
\usepackage{amsmath,amssymb,amsfonts}%
\usepackage{amsthm}%
\usepackage{mathrsfs}%
\usepackage[title]{appendix}%
\usepackage[table]{xcolor}%
\usepackage{textcomp}%
\usepackage{manyfoot}%
\usepackage{booktabs}%
\usepackage{algorithm}%
\usepackage{algorithmicx}%
\usepackage{algpseudocode}%
\usepackage{listings}%
\usepackage{tabularx}%
\usepackage{makecell}%
\usepackage{float}
\usepackage{placeins}
\usepackage{afterpage}
\usepackage{setspace}
\usepackage{geometry}

\usepackage{caption}
\theoremstyle{thmstyleone}%
\theoremstyle{thmstyletwo}%
\theoremstyle{thmstylethree}%

\begin{document}

\title[FESSM]{A frame-event multimodal sensor-fusion approach for low-latency detection and tracking}

\author[1]{\fnm{Eric Yeu-Jer} \sur{Lee}} %\email{ericylee@umich.edu}
\author[1]{\fnm{Soo Hyung} \sur{Lee}}%\email{soohylee@umich.edu}
\author[1]{\fnm{Xiaoyu} \sur{Zhang}}%\email{zxygo@umich.edu}
\author[1]{\fnm{Sen} \sur{Lu}}%\email{senlu@umich.edu}
\author*[1]{\fnm{Wei D.} \sur{Lu}}\email{wluee@umich.edu}

\affil*[1]{\orgdiv{Department of Electrical Engineering and Computer
  Science}, \orgname{University of Michigan},
  \orgaddress{\city{Ann Arbor}, \postcode{48105}, \state{MI},
  \country{USA}}}


% 178 words
\abstract{
The ability to perceive continuously is critical in many applications. Traditional frame-based cameras leave blind times of tens of milliseconds between frames, during which scene dynamics are lost. Fusion methods aim to address this gap with low bandwidth and low latency event cameras while preserving the rich spatial context of images. However, existing methods based on attention- and graph-based operations are not well suited for edge hardware. Here we introduce a state-space model (SSM) based framework that enables effective multimodal sensor fusion, preserving both rich scene semantics and low-latency continuous updates between frames. The proposed multimodal sensing system reaches effective update rates equivalent to 5{,}000-frames-per-second cameras at conventional sensor bandwidth, and achieves state-of-the-art performance for object detection and multi-object tracking. Since the SSM effectively captures spatiotemporal features from the sensors, the system can maintain robust performance even when half of the input frames are dropped, allowing further reduction of frame-based sensing if needed. The event pathway can be mapped onto efficient compute-in-memory hardware, allowing real-time, ultra-low latency processing. These results suggest a route towards low-power and high performance edge sensing and perception systems through algorithm--hardware co-design.
}

%%================================%%
%% Sample for structured abstract %%
%%================================%%

% \abstract{\textbf{Purpose:} The abstract serves both as a general introduction to the topic and as a brief, non-technical summary of the main results and their implications. The abstract must not include subheadings (unless expressly permitted in the journal's Instructions to Authors), equations or citations. As a guide the abstract should not exceed 200 words. Most journals do not set a hard limit however authors are advised to check the author instructions for the journal they are submitting to.




\maketitle

\section{Introduction}\label{sec:Intro}

Autonomous perception requires sensors that are both fast and accurate. Existing digital color (Red, Green, and Blue - RGB) cameras provide rich semantic context and texture, but their low frame rates create ``blind times'' between the frames, i.e. 50 ms for a typical 20 frames-per-second (fps) camera, during which critical scene dynamics are
lost~\cite{gehrig2024low,falanga2020dynamic}. Bio-inspired event
cameras~\cite{brandli2014davis,delbruck2016neuromorophic,gallego2020event} address this gap by capturing asynchronous pixel-level intensity changes at microsecond resolution, offering high dynamic range and negligible motion blur~\cite{wang2023visevent,cui2026peod}. However, the sparse events lack the rich spatial context of images. Fusing the dense frame-based semantics of RGB sensors with the sparse asynchronous data of event cameras remains an open challenge for real-time perception.
 
Recent advances, represented by the pioneering work of DAGr~\cite{gehrig2024low}, combine convolutional networks for images with asynchronous graph neural networks that fill the gaps between frames, preserving the detection accuracy between frames. The graph based processing is efficient in operation count, but its irregular, data-dependent computation poses challenges for edge hardware accelerators~\cite{cai2019fully,aguirre2024hardware}. Other event detectors trade accuracy for
efficiency~\cite{schaefer2022aegnn,cordone2022object} or rely on dense recurrent backbones~\cite{perot2020learning,gehrig2023recurrent}. Transformer-based cross-modality RGB-event fusion has achieved high accuracy, but is compute- and memory-demanding for edge deployments~\cite{li2023sodformer,tang2025revisiting}.

State-space models (SSMs)~\cite{hamilton1994state,gu2021efficiently,smith2022simplified,gu2023mamba}, originally developed in control theory, have emerged as powerful tools for sequence processing. SSMs are based on continuous-time state updates, making them suitable for real-time scene updates and analysis. They have shown strong performance in modeling long-sequence dependencies, and can be mapped on efficient compute-in-memory (CIM) hardware~\cite{zhang2026compute}. SSMs have been extended to vision processing through selective scan~\cite{liu2024vmamba,zhu2024vision} and to event-based perception through continuous-time and sparsified variants~\cite{zubic2024state,yang2025smamba,schone2024scalable}. Models including Mamba have recently been applied to RGB-event and event-only tracking~\cite{huang2024mamba,wang2025mambaevt}, targeting template-based single-object tracking (SOT)~\cite{wang2023visevent,tang2025revisiting,wang2024event} where the target is specified in advance. However, for applications such as automotive perception, object detection and multi-object tracking (MOT) must be delivered together~\cite{magrini2025fred,wang2026femot}.

\begin{figure}[t]
\centering
\includegraphics[width=1.0\linewidth]{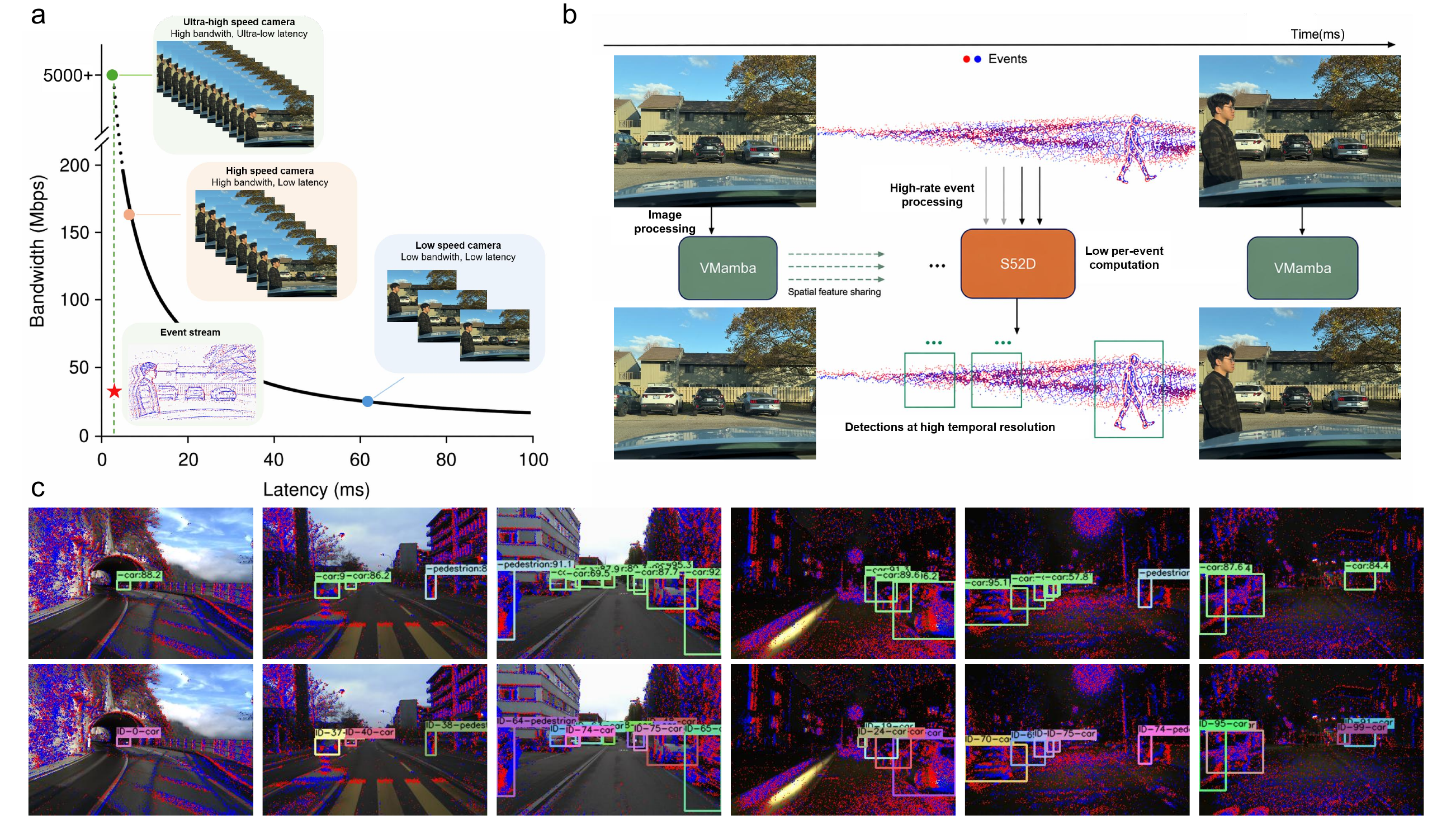}
\caption{\textbf{Perception through the blind time between frames.}
\textbf{a}, Bandwidth--latency trade-off across camera modalities. Frame-based cameras trade bandwidth against latency; FESSM (red star) offers low-latency at the bandwidth of a 20\,FPS sensor by refining detections from the event stream between frames.
\textbf{b}, Event-driven perception between RGB frames. The RGB frame is processed once by the VMamba image branch at $t=0$, and the S52D event branch then updates continuously from incoming events, sharing spatial features in a common latent space and producing detections at high temporal resolution until the next frame arrives.
\textbf{c}, Qualitative results on DSEC-Detection test scenes,
including tunnel, low-light, and urban conditions: detection (top, class and confidence) and multi-object tracking (bottom, track identities) with events overlaid in red/blue.}
\label{fig:fusion}
\end{figure}

In this study, we present an SSM-based sensor-fusion system, Frame--Event Multimodal State-space Model (FESSM), for accurate and low-latency multi-object detection and tracking (Fig.~\ref{fig:fusion}). The RGB frame branch anchors scene semantics, while the state in the event-branch evolves in continuous time under linear dynamics, allowing it to process sparse, asynchronous events at a much faster rate without requiring high bandwidth (Fig.~\ref{fig:fusion}a). The two modalities are merged in the latent representation, with multiscale image features obtained from a VMamba backbone~\cite{liu2024vmamba} progressively fused with the per-pixel temporal representations of an event backbone built from two-dimensional S5 blocks (S52D) (Fig.~\ref{fig:fusion}b). A dual detection head decodes the fused representation and feeds directly into a tracking-by-detection pipeline~\cite{bewley2016simple}, giving continuous multi-object perception without a predefined template. On the commonly used DSEC-Detection benchmark~\cite{gehrig2021dsec,gehrig2024low}, FESSM maintains state-of-the-art detection accuracy throughout the full inter-frame interval. The same framework supports multi-object tracking (Fig.~\ref{fig:fusion}c), and remains effective even when the RGB frame rate is halved, thereby further reducing power and bandwidth required from the RGB sensor.

By implementing the event branch in a non-selective, real-valued diagonal SSM, real-time computation can be performed on CIM hardware such as those based on analog memristive devices~\cite{zhang2026compute}. In FESSM, the event branch costs 0.032\,MFLOPs per event on average and can refine detections at an effective update rate of up to $\approx$5,000\,Hz, matching the latency of a high-speed camera. When mapped on fabricated multilevel ReRAM macro~\cite{correll20258}, the event branch fits on thirteen $128\times32$ crossbar arrays with 8-bit weights at negligible accuracy loss. The analog workload is $\approx$0.22\,mJ per inter-frame interval ($\approx$4.5\,mW sustained) at the measured 65\,nm process, suggesting a promising pathway toward energy-efficient perception at the edge.

%%%%%%% Intro
%%%%%%%%%%%%%%%%%

%%%%%%% Model %%%%%%%%%%%%%%%%%%%%%
\begin{figure}[!t]
\centering 
\includegraphics[width=1.0\linewidth]{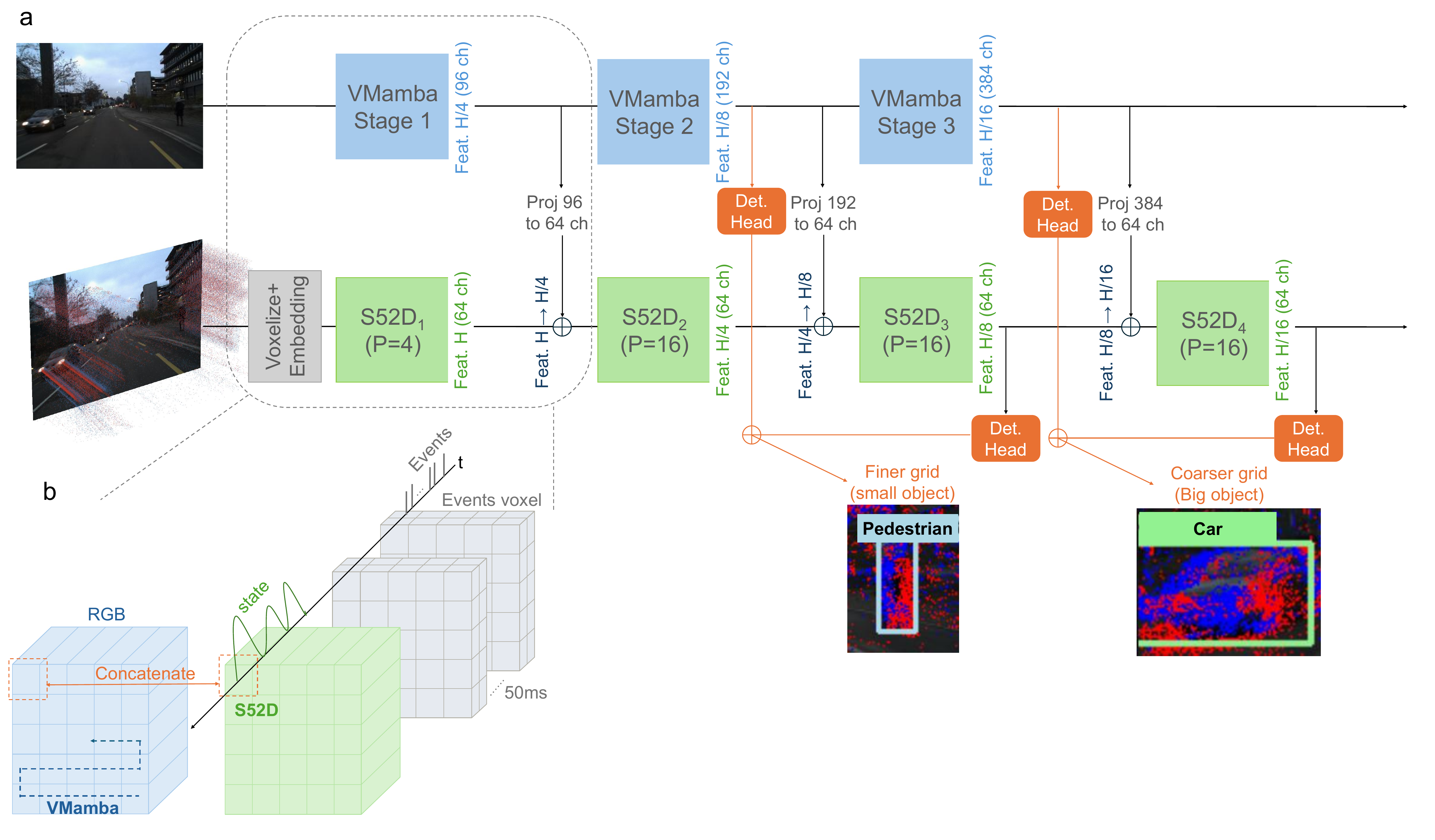}
\caption{\textbf{FESSM architecture.}
\textbf{a}, The RGB image is encoded by the VMamba backbone (blue), producing features at $H/4$, $H/8$, and $H/16$ that are projected to 64 channels. The voxelized event stream is embedded and processed by four S52D stages (green), each evolving an independent per-pixel state of $P=(4,16,16,16)$ for S52D$_1$--S52D$_4$ and outputting 64 channels to match the image branch.
\textbf{b}, Pixel-wise frame--event fusion at one stage (zoom-in of the dashed region in \textbf{a}). The S52D block runs its per-pixel state update across the $T$ bins of the event voxel spanning one 50\,ms inter-frame interval, producing a latent feature that carries the temporal information of the event stream. This latent feature is then concatenated channel-wise at each spatial location with the static RGB feature from the VMamba backbone, which carries the spatial semantics; the fused tensor is propagated to the next S52D stage, so cross-modal fusion is absorbed into that stage's linear input projection.}
 
\label{fig:model}
\end{figure}
%%%%%%%%%%%%%%%%%%%%%%%%%%%%%

\section*{Results}\label{sec:results}

% -----------------------------------------------------------
% 1. FESSM ARCHITECTURE
% -------------------------------------------------------------
\subsection*{Model architecture}\label{sec:FESSM architecture}
FESSM is a multimodal frame--event object detector that fuses the complementary strengths of images and event streams in a shared latent feature space (Fig.~\ref{fig:model}). A VMamba backbone~\cite{liu2024vmamba} extracts multiscale spatial representations from the RGB image, while an S52D temporal backbone, consisting of a pixelwise diagonal state-space model with an independent temporal state at each spatial location, models long-range dynamics from the event stream. The two modalities are progressively fused at the $H/4$, $H/8$, and $H/16$ resolutions, and a dual detection head combines their predictions through logit-level fusion. Critically for the results that follow, the RGB image is processed only once per frame, whereas the event backbone updates continuously with incoming events, allowing the fused representation to be refined throughout the interval between frames rather than held static. Unless otherwise stated, FESSM refers to the dual-head model, which uses both the event and image detection heads, with alternative configurations specified where applicable. Full architectural and training details are given in Methods.

%%%%%%% FESSM_acc %%%%%%%%%%%
\begin{figure}[t]
 
\centering 
\includegraphics[width=1.0\linewidth]{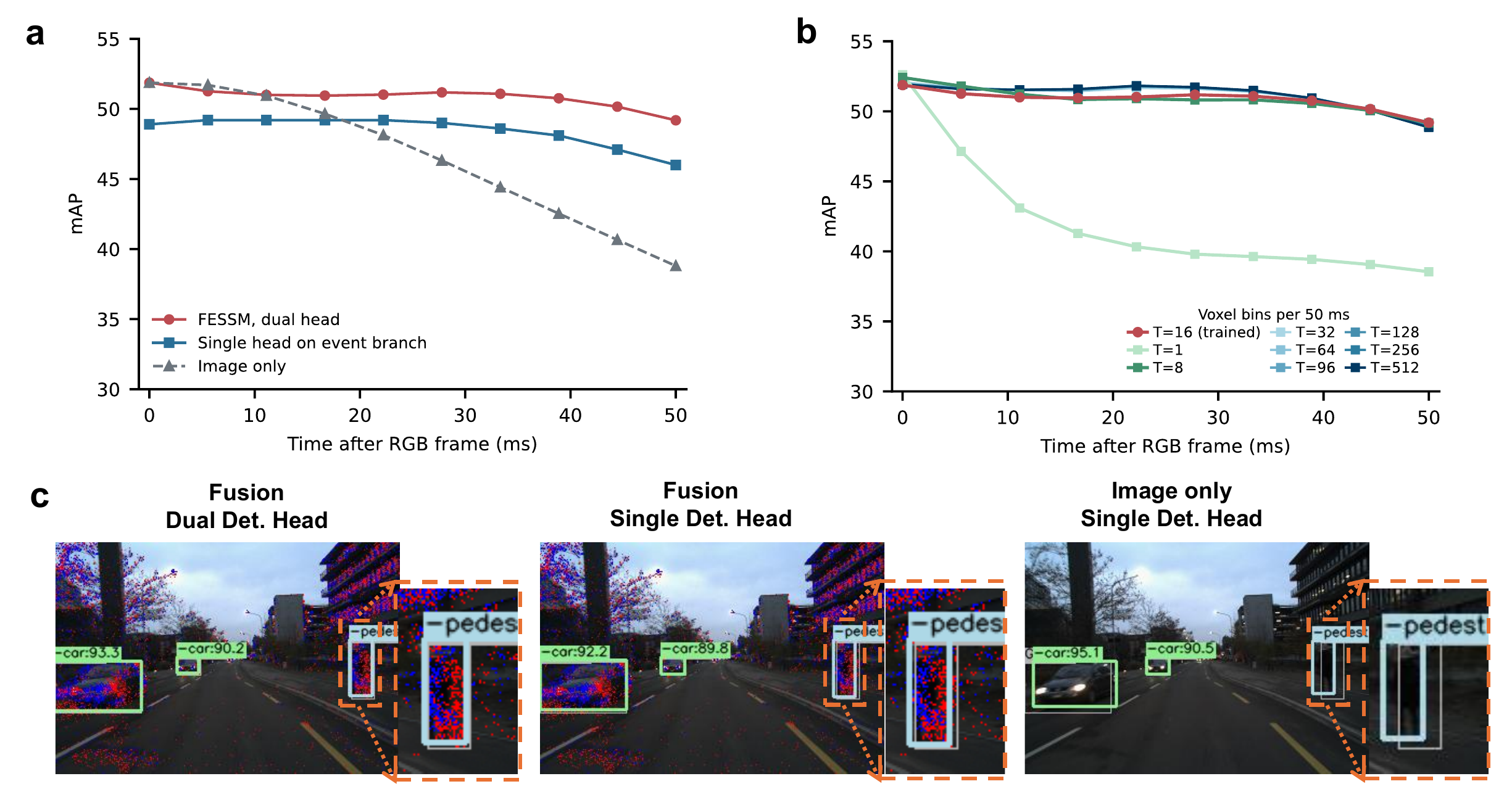}
\caption{\textbf{Detection accuracy and robustness to event temporal granularity.}
\textbf{a}, Detection accuracy (mAP) on the DSEC-Detection test split versus time after the RGB frame, over the 50\,ms inter-frame interval. Three configurations are shown: dual-head FESSM, a single detection head on the event branch, and an image-only baseline. 
\textbf{b}, Detection accuracy versus time after the RGB frame for a model trained at $T=16$ event bins per interval. The model is evaluated, without retraining, at bin counts from $T=1$ to $T=512$.
\textbf{c}, Qualitative detections at $t=50$\,ms on a test scene for the three configurations in \textbf{a}. Green and blue boxes are detection predictions, labelled with class and confidence score; grey boxes are ground truth. The offset between coloured boxes and their corresponding grey box indicates localization error. The insets magnify a detected object.}
\label{fig:FESSM_acc}
 
\end{figure}
%%%%%%%%%%%%%%%%%%%%%%%%%%%%%%%

% -----------------------------------------------------
% 2. DETECTION PERFORMANCE
% -----------------------------------------------------
\subsection*{Detection performance}\label{sec:detection}
FESSM sustains detection accuracy across the full inter-frame interval, whereas an image-only baseline degrades steeply (Fig.~\ref{fig:FESSM_acc}a). At 0\,ms, where detection relies solely on the input image, FESSM achieves 51.87\,mAP. In between the frames, objects move away from their positions captured in the original frame, so the accuracy of the image-only baseline decreases, with the largest drop in accuracy occurring just before the next RGB frame arrives, i.e., falling to 38.80\,mAP in Fig.~\ref{fig:FESSM_acc}a. FESSM integrates the accumulated event stream to capture scene dynamics between the consecutive frames, maintaining high accuracy throughout, i.e., 49.00\,mAP at 50\,ms.  Relative to the prior state of the art on this benchmark, DAGr~\cite{gehrig2024low}, FESSM achieves 4.8 to 8.4\,mAP higher accuracy throughout (Table~\ref{tab:acc_cplx}).

FESSM requires a small model size (21\,M parameters) and low computational complexity (Table~\ref{tab:acc_cplx}). The image backbone costs 11.7\,GFLOPs once per frame and the event backbone requires 17.1\,GFLOPs over the 50\,ms interval. These properties further suggest its potential for energy and compute-constrained edge use cases.
% Its S52D event backbone is also constructed to be CIM-compatible, a property we quantify below (see `CIM-friendly realization of the event branch').

%%%%%%%%%%%%%%%%%%%%%%%%
% Merged detection accuracy + complexity
%%%%%%% Table: detection accuracy + complexity (sn-jnl compatible) %%%%%%%
\begin{table}[t]
\centering
\setlength{\tabcolsep}{3pt}
\renewcommand{\arraystretch}{1.15}
\caption{\textbf{Detection accuracy and computational complexity on the DSEC-Detection test split.} mAP at $t=0$\,ms, at the best offset within the interval (Max), and at $t=50$\,ms. Events indicates whether the event stream is available between frames. VMamba is evaluated from the image branch of FESSM alone, without the event pathway. DAGr is calculated in its full configurations instead of its reduced-compute voxel-pooling variants. Bold, best value per column.}
\label{tab:acc_cplx}
\begin{tabular}{@{}llcccccc@{}}
\toprule
& & & \multicolumn{3}{c}{Detection accuracy (mAP)$^{\ddagger}$} & \multicolumn{2}{c}{Complexity}\\
\cmidrule(lr){4-6}\cmidrule(l){7-8}
Method & Configuration & Events & 0\,ms & Max & 50\,ms
& Params & \begin{tabular}[c]{@{}c@{}}MFLOPs\\per event\end{tabular}\\
\midrule
FESSM\,[Ours] & Dual head & Yes
& \textbf{51.87} & \textbf{51.87} & \textbf{49.00}
& \textbf{21.0\,M} & \textbf{0.032}$^{\dagger}$\\
FESSM\,[Ours] & \begin{tabular}[c]{@{}l@{}}Single head,\\event branch\end{tabular} & Yes
& 48.90 & 49.20 & 46.00
& --- & 0.032$^{\dagger}$\\
\cmidrule(lr){1-8}
VMamba & Image-only & No & \textbf{51.87} & \textbf{51.87} & 38.80 & --- & ---\\
\midrule
DAGr-S & +\,ResNet34 & Yes & 40.30 & 41.40 & 41.00 & 30.0\,M & 6.57\\
DAGr-S & +\,ResNet50 & Yes & 43.50 & 44.50 & 44.20 & 34.5\,M & 6.41\\
\cmidrule(lr){1-8}
YOLOX & +\,ResNet34 & No & 40.30 & 40.30 & 30.70 & --- & ---\\
YOLOX & +\,ResNet50 & No & 43.50 & 43.50 & 32.70 & --- & ---\\
\botrule
\end{tabular}
\footnotetext{$^{\dagger}$Obtained from event-backbone FLOPs divided by the average event count in a 50\,ms interval; not directly comparable across methods, which process events differently.}
\footnotetext{$^{\ddagger}$All mAP values use the interpolated-ground-truth inter-frame protocol of Gehrig et al.~\cite{gehrig2024low}; DAGr accuracy is taken from its time-resolved evaluation and complexity from its full-test-set comparison.}
\end{table}
%%%%%%%%%%%%%%%%

% -------------------------------------------------------------
% 3. FUSION AND DUAL-HEAD DESIGN
% NOTE: overlaps Methods sec:head (detach/residual). Methods should carry % the mechanism; Results should carry only the numbers.
% -------------------------------------------------------------

\subsection*{Fusion and dual-head design}\label{results: Fusion design}

To isolate the contributions of multiscale latent-space fusion and the dual detection head, we compare three configurations across the inter-frame interval (Fig.~\ref{fig:FESSM_acc}a and Table~\ref{tab:acc_cplx}). Because no events have yet arrived at $t=0$\,ms, the dual-head model reduces to its image branch (Methods, `Detection head') and matches the image-only
baseline at 51.87\,mAP. A standalone single-head variant that decodes the fused representation using only the event detection head starts at 48.90\,mAP.
 
The configurations diverge over the interval. The image-only baseline falls to 38.8\,mAP at 50\,ms as the frame becomes stale, whereas the single-head variant maintains 46.0\,mAP. The single-head variant therefore sustains near-peak accuracy, showing that latent-space fusion transfers spatial semantics into the event stream effectively enough to produce accurate detections  (Fig.~\ref{fig:FESSM_acc}c). The full dual-head FESSM reaches 49.00\,mAP at 50\,ms, 3.0\,mAP points above the single-head variant, reflecting both cross-modal complementarity and the optimization of events as corrections to image prediction, described in Methods.

% -------------------------------------------------------------
% 4. ROBUSTNESS TO TEMPORAL GRANULARITY
% NOTE: mechanism (Delta-t rescaling / quadrature) is derived in Methods
% -------------------------------------------------------------
\subsection *{Robustness to temporal granularity} \label{Asynchronism}

FESSM is trained with 16 temporal bins per 50\,ms interval and evaluated, without retraining, at bin counts from $T=1$ to $T=512$ (Fig.~\ref{fig:FESSM_acc}b). As derived in Methods, the discretization rescales both the state decay and the voxel input amplitude, so coarse and fine binnings take few large and many small steps to approximate the same continuous-time integral, reaching nearly the same state in the end. For $T\geq 8$, the interval-averaged accuracy varies by less than 0.31\,mAP across a 64$\times$ change in discretization, showing the model's ability to refine detections without retraining. The single-bin $T=1$ case is the exception, because a single bin retains no temporal ordering and reduces the temporal dynamics to simple spike accumulation. These results are therefore consistent with the model learning continuous-time dynamics rather than a fixed step sequence.

% ---------------------------------------------------------
% 5. TRACKING PERFORMANCE
% ---------------------------------------------------------
\subsection*{Tracking Performance} \label{Tracking}

We evaluate multi-object tracking (MOT) on the DSEC-Detection~\cite{gehrig2021dsec,gehrig2024low} test split using its track identity annotations. MOT is critical to tasks such as autonomous driving, requiring every object in the scene to be detected and its identity maintained over time, rather than a single predefined target as in single-object tracking. We adopt a two-stage tracking-by-detection pipeline: FESSM produces detections at each interval, and a standard association step then links detections across consecutive frames by spatial overlap alone, without tracking-specific training. Since no published frame--event fusion method reports tracking on DSEC-Detection across the inter-frame interval, we construct baseline results from the strongest available detector, DAGr-S+ResNet50, the highest-accuracy configuration of DAGr~\cite{gehrig2024low}. Both DAGr-S+ResNet50 and FESSM are evaluated under the same inter-frame protocol and passed through the identical pipeline, with both methods at a matched detection confidence threshold of 0.5.
 
\begin{figure}[t]
\centering
\setlength{\tabcolsep}{4pt}
% ==================== (a) MOT quantitative results ====================
\makebox[\linewidth][l]{\textbf{a}}
 
\vspace{1mm}
 
\begin{tabular}{lcccccc}
\toprule
Setting &
HOTA$\uparrow$ &
DetA$\uparrow$ &
AssA$\uparrow$ &
IDF1$\uparrow$ &
MOTA$\uparrow$ &
MOTP$\uparrow$ \\
\midrule
 
DAGr-S+ResNet50, 50\,ms~\cite{gehrig2024low}
& 57.9
& 51.9
& 65.1
& 71.7
& 59.5
& 81.5 \\
 
FESSM, 50\,ms
& \textbf{63.9}
& \textbf{59.8}
& \textbf{68.8}
& \textbf{77.8}
& \textbf{69.4}
& \textbf{83.0} \\
 
\midrule
 
FESSM, 100\,ms
& 60.2
& 55.2
& 66.4
& 75.8
& 64.1
& 79.8 \\
 
FESSM, 150\,ms
& 55.2
& 49.5
& 63.1
& 71.3
& 55.0
& 76.3 \\
 
\bottomrule
\end{tabular}
 
\vspace{0.5mm}
 
% ==================== (b) Tracking visualization ====================
\makebox[\linewidth][l]{\textbf{b}}
 
\vspace{1mm}
 
\includegraphics[width=\linewidth]{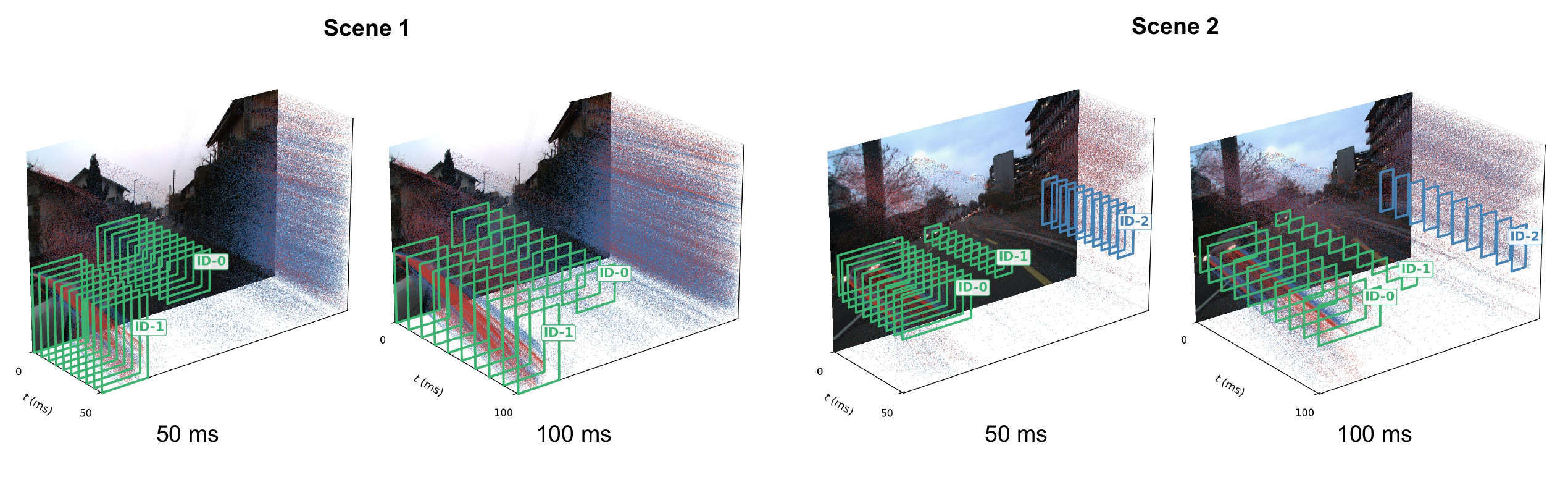}
 
\caption{\textbf{Multi-object tracking on the DSEC-Detection test split.}
\textbf{a}, Tracking-by-detection results with IoU\,$\geq 0.5$ matching, confidence 0.5 and NMS 0.45. The same association step is applied to both DAGr-S+ResNet50 and FESSM.
Upper block, matched 50\,ms interval; lower block, FESSM at longer RGB frame intervals without retraining. Higher is better for all metrics. Bold, best at the matched interval.
\textbf{b}, Tracked objects through the inter-frame interval for two test scenes, each at the native 50\,ms RGB interval and at 100\,ms. The RGB frame is shown at the back plane, events as red and blue points, and detections as boxes placed at their prediction time along the $t$ axis. A maintained identity appears as a coherent progression of boxes. The box labels mark object identities.}
 
\label{fig:MOT}
\end{figure}

FESSM attains 63.9\% HOTA and 77.8\% IDF1~\cite{ristani2016performance}, exceeding the baseline on all six reported metrics of the HOTA-family~\cite{luiten2020hota} and CLEAR-MOT~\cite{bernardin2008evaluating} protocols (Fig.~\ref{fig:MOT}a). The improvement is observed in both detection and association performance, with DetA by 7.9 and AssA by 3.7 points, which measures how object identities are consistently maintained across frames. We hypothesize that the continuous event information captured by the S52D branch helps maintain accurate detections between frames, supporting more reliable spatial-overlap association. To test this hypothesis, we evaluated object tracking beyond the native 50\,ms interval, as shown in Fig.~\ref{fig:MOT}b, validating the tracked objects can maintain consistent identities even at the extended 100\,ms interval. Other extended CLEAR-MOT statistics, per-sequence breakdowns, operating-point sensitivity analysis, and per-trajectory evaluations are provided in the Supplementary Information.

%%%%%%%%%%%%%%%% MOT Figure + Table %%%%%%%%
%%%%%%%%%%%%%%%%%%%%%%%%%%%%%%%%%%%%%%%%%%%%%%%%%%

% -------------------------------------------------------------
% 5. ROBUSTNESS TO REDUCED FRAME RATE
% -------------------------------------------------------------
\subsection*{Robustness to Reduced Frame Rate}\label{sec:Frame Rate}

The frame-event fusion allows FESSM to operate at equivalent to a 5{,}000-fps camera at the bandwidth of a $\sim$45-fps camera~\cite{gehrig2024low}, maintaining above 49\,mAP at any query time within the 50\,ms inter-frame interval. These results use RGB frame pairs spaced 50\,ms apart, the native rate (20-fps) of the DSEC RGB sensor~\cite{gehrig2021dsec,gehrig2024low}. Since RGB frame rate is a primary driver of sensor read-out power, bandwidth and downstream compute, coarser RGB sampling will translate directly into system efficiency. Because FESSM's event branch operates continuously and independently of the RGB frame boundary, its detections can potentially support tracking at reduced RGB frame rates.

We evaluate the same tracking-by-detection pipeline at RGB frame intervals of 100\,ms (10-fps) and 150\,ms (6.7-fps), half and one-third the native rate by skipping half and two-thirds of the frames, respectively, without retraining or interval-specific tuning (Fig.~\ref{fig:MOT}a, lower block). Halving the RGB frame rate to 100\,ms reduces HOTA by 3.7 and IDF1 by 2.0 points relative to native 50\,ms operation, and a decline of 5.3 and 1.7 points respectively in MOTA and MOTP. These results, except for MOTP, are still higher than the baseline using twice the frame rate. Further reducing the frame rate to 6.7-fps (150\,ms interval) leads to a greater accuracy drop, with an additional loss of 5.0 HOTA and 4.5 IDF1 points. These results show that event-driven refinement can largely compensate for reduced RGB sampling up to approximately 100\,ms under the scene dynamics of the DSEC-Detection test split. Halving the RGB frame rate also reduces RGB read-out and image-branch computation by half, while the event-branch workload per unit time remains unchanged, as discussed below.

%%%%%%% FESSM_acc / fps %%%%%%%%%%%
%\begin{figure}[!t]
%\centering
%\includegraphics[width=1.0\linewidth]{Figures/ch4_acc.pdf}
%\caption{\textbf{Streaming readout rate and equivalent frame rate.}
%\textbf{a}, Detection accuracy across the inter-frame interval for bin
%counts $T=8$ to $T=512$, decoded from a single causal forward pass with
%a detection emitted after each event bin. The bin count sets the effective readout rate ($50\,\text{ms}/T$ per detection), giving 160\,Hz at $T=8$ and up to 10{,}240\,Hz at $T=512$, all from one trained model without any architectural change.
%\textbf{b}, Peak mAP and end-of-interval mAP versus readout rate. Accuracy is essentially unchanged across the range, so FESSM reaches effective update rates equivalent to 1{,}280-frames-per-second cameras at conventional sensor bandwidth.}
%\label{fig:FESSM_fps}
% \end{figure}
%%%%%%%%%%%%%%%%%%%%%%%%%%%%%%%

%%%%%%% CIM  %%%%%%%%%%%%%
\begin{figure}[p]
\centering
\includegraphics[width=0.77\linewidth]{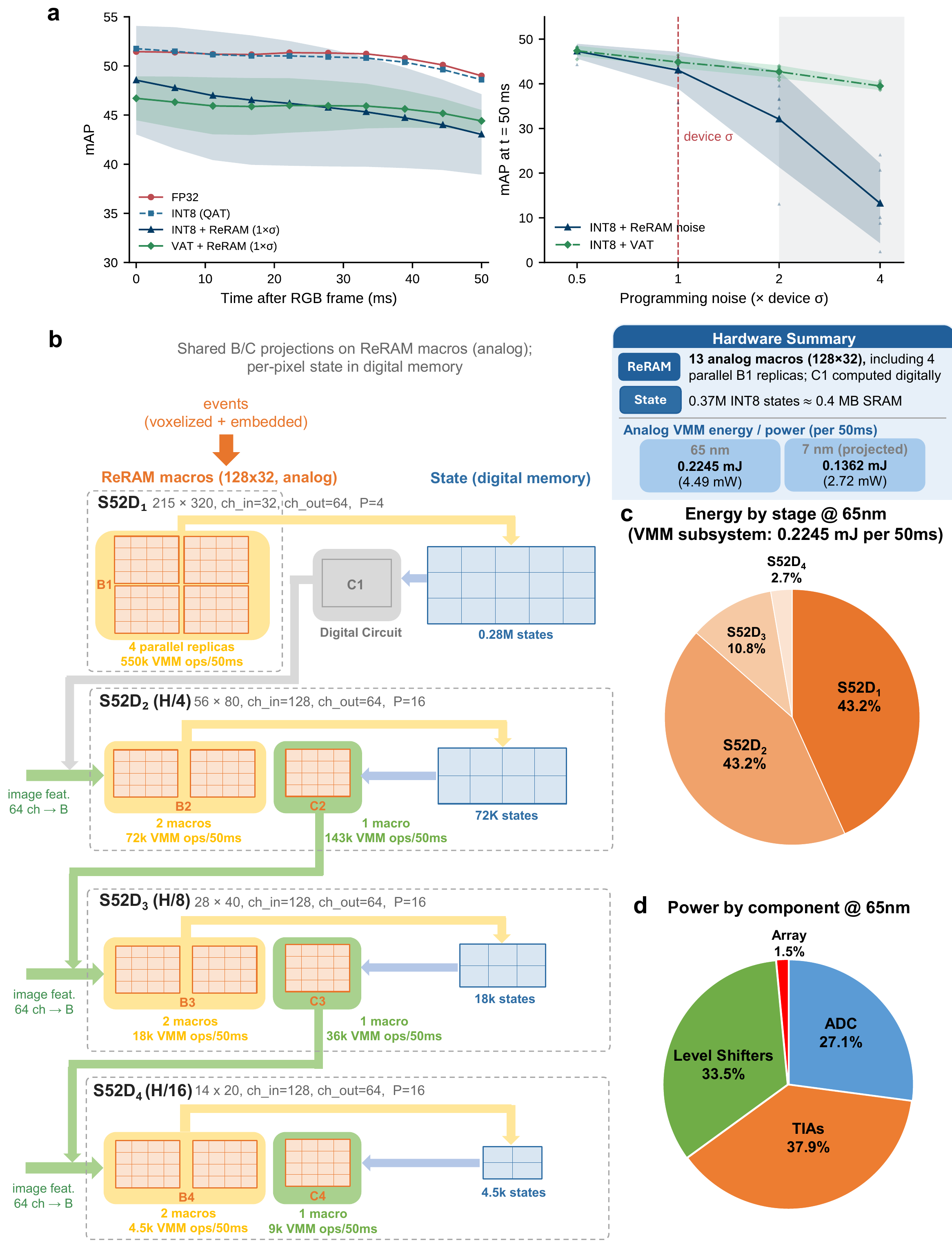}
\caption{\textbf{Compute-in-memory implementation of the event branch.}
\textbf{a}, Detection accuracy under INT8 quantization and ReRAM programming noise. \textbf{Left:} mAP across the inter-frame interval for FP32, INT8 after quantization-aware training (QAT), and INT8 with ($1\times\sigma$) of measured device noise without and with variation-aware training (VAT). \textbf{Right:} mAP at $t=50$\,ms versus programming variations~\cite{correll20258}, with and without VAT. Shaded region to the right corresponds to $\geq 2\times$ beyond normal device operation. Lines: mean; bands: standard deviation. Noise modeling discussed in Methods.
\textbf{b}, Per-stage mapping of the four S52D stages onto ReRAM crossbar macros. The crossbar-mapped projections ($\mathbf{B}_{1\text{--}4}$ and $\mathbf{C}_{2\text{--}4}$) occupy $128\times32$ analog macros (orange and green, respectively), with $\mathbf{B}_1$ replicated across four parallel macros that each process one quarter of the spatial grid; $\mathbf{C}_1$ runs on a digital datapath and the per-pixel states are held in digital memory (blue). Image features enter each fusion stage at $\mathbf{B}$.
\textbf{c}, Energy per 50\,ms interval by stage.
\textbf{d}, Power by circuit block. \textbf{c} and \textbf{d} use the measured 65\,nm macro~\cite{correll20258} (Methods, Table~\ref{tab:node_scaling}).}
\label{fig:CIM}
\end{figure}
%%%%%%%%%%%%%%%%%%%%%%%%%

% --------------------------------------------------------
% 6. CIM-FRIENDLY REALIZATION OF THE EVENT BRANCH  (INT8 / T=8 / 7nm)
% Aligned with chap4: uniform 128x32 cores, 13 macros,
% 0.22 mJ / 4.5 mW at 65nm, 0.14 mJ / 2.7 mW at 7nm.
% --------------------------------------------------------

\subsection*{CIM-implementation of the event branch}\label{sec:CIM}
FESSM's event branch is designed to be compatible with weight-stationary CIM hardware, adopting the approach of real-valued diagonal state-space models~\cite{zhang2026compute} (see Methods). Its diagonal state-space recurrence is non-selective: the input and output projection matrices $B$ and $C$ are fixed after training and shared across spatial locations and time steps, allowing the corresponding vector-matrix multiplication (VMM) operations to be performed directly in analog ReRAM crossbars. Because the decay constant $\Lambda$ and the per-dimension time-scale $\Delta$ are also fixed at inference, the effective decay can be precomputed. This distinguishes the event branch from selective architectures such as VMamba~\cite{liu2024vmamba} and Vision Mamba~\cite{zhu2024vision}, whose input-dependent $\{B, C, \Delta\}$ prevent a fully weight-stationary implementation. Since the event-branch requires very high rate processing, the ability to map this branch on low-power and low-latency CIM hardware is highly beneficial to edge system adoptions.

On the other hand, we found the RGB image branch benefits from the increased processing capabilities of selective-scan VMamba. Replacing the VMamba in the image branch with an equivalent non-selective S5 architecture reduces accuracy by approximately 8\,mAP uniformly across the interval (Supplementary Table~\ref{stab:nonselective}). Since the image branch is evaluated only once per 50\,ms RGB frame (20\,Hz), running it on digital hardware will not incur meaningful penalty to the overall system latency and energy consumption. 

We thus envision the FESSM system to be mapped in a hybrid digital-CIM system. In the event branch, the $B$ and $C$ projection weights are mapped onto analog crossbars, and the states stored in digital memory. Because the weights are shared across all pixels, the baseline macro allocation is determined by the channel dimensions, while the full-resolution encoder projection $\mathbf{B}_1$ is replicated across four macros to meet the required throughput. We map each INT8 weight onto the fabricated multilevel ReRAM macro of Correll et al.~\cite{correll20258} using uniform $128\times32$ cores, with signed conductances $G^{+}/G^{-}$ represented by separate rows so that the sign is resolved on the row side without column duplication. Quantizing the crossbar-mapped projections and input embedding to 8-bit integer precision using quantization-aware training~\cite{jacob2018quantization, meng2025noise} led to negligible loss in detection accuracy (Fig.~\ref{fig:CIM}a). The four S52D stages occupy thirteen analog macros in total (Fig.~\ref{fig:CIM}b and Supplementary Table~\ref{tab:cim_mapping}). Since the S52D$_1$ output projection $C_1$ ($4\to64$) is small and would occupy only a fraction of a $128\times32$ core, we opt to run it on a digital block rather than on a crossbar. These projections account for essentially all of the event branch's multiply--accumulate (MAC) operations, and running them on the crossbars avoids repeated weight movement during computation. 

FESSM requires an independent state at every pixel, so the event encoder alone maintains $\approx 2.8\times10^{5}$ state values and $\approx 3.7\times10^{5}$ across all four stages (Supplementary Table~\ref{tab:cim_mapping}). These states $h(x,y)$ are held in digital SRAM since they require frequent updates.
 
Combining the measured block energies of the fabricated 65\,nm ReRAM macro of Correll et al.~\cite{correll20258} with the event branch's analog workload at $T=8$ bins ($\approx 8.3\times10^{5}$ VMM operations per 50\,ms interval), the projection operations consume $\approx 0.22$\,mJ per interval, or $\approx 4.5$\,mW sustained. These estimates include the full 65\,nm analog periphery, with the ReRAM array itself accounting for less than 2\% of power, leaving the mixed-signal periphery as the main target for improvement. To quantify this potential, we project the same workload to advanced CMOS nodes using a block-aware scaling model rather than treating the entire macro as standard-cell logic (see Methods, `CIM mapping and per-stage arithmetic'). The projected power decreases from $\approx 4.5$\,mW at 65\,nm to $\approx 2.7$\,mW at 7\,nm (Supplementary Table~\ref{tab:node_scaling}), with diminishing gains at smaller nodes as analog periphery scaling becomes the limiting factor. 
 
We assess two analog non-idealities on the INT8 model. Converter noise, drawn at every read from the measured MAC signal-to-noise ratio of the source macro, changes detection accuracy by only $\approx 0.3$\,mAP even when scaled to four times the device noise level (Methods, Supplementary Table~\ref{tab:cim_noise}). Programming error on the mapped weights has a greater impact. Applying independent Gaussian error to each cell using the programming-error reported from the fabricated multilevel ReRAM macro reduces accuracy at 50\,ms from 48.60 to $43.0\pm 4.1$\,mAP across five programming realizations (Fig.~\ref{fig:CIM}a and Supplementary Table~\ref{tab:vat_noise}).
 
Variation-aware training (VAT) recovers part of this loss by injecting the same per-cell noise during fine-tuning of the INT8 model, improving robustness to programming variations~\cite{joshi2020accurate,meng2025noise}. At the measured device variation level, accuracy rises from $43.0\pm 4.1$ to $44.9\pm 1.3$\,mAP with a tighter distribution, within 3.7\,mAP of the noise-free INT8 model. Even at $4\times$ the measured device variation level the VAT model still reaches $39.5\pm 1.1$\,mAP, where the model without VAT collapses to $13.2\pm 8.9$\,mAP (Fig.~\ref{fig:CIM}a).

% -----------------------------------------------------------
% DISCUSSION
% Nature Sensors: Discussion carries no subheadings.
% -----------------------------------------------------------
\section*{Discussion}\label{sec:discussion}
 
In this study, we presented a multimodal sensor-fusion framework in which RGB frames provide the semantic anchor and the event stream continuously refines it. A guiding principle of the design is that the two modalities are merged in a shared latent space before state propagation, rather than being combined only at the output. Detection accuracy remains high throughout the inter-frame interval, allowing the model to perceive during the blind time between frames. The same detections are used for multi-object tracking with simple overlap association, improving both localization and identity persistence without tracking-specific machinery. Because the event branch maintains accurate detections between frames, the RGB stream can operate at half its native rate with only a modest tracking accuracy drop, translating temporal robustness into sensor power and bandwidth savings.
 
Unlike attention-based multimodal detectors, whose input-dependent interaction matrices must be recomputed at every step, FESSM is designed for weight-stationary CIM hardware by keeping the event branch non-selective and real-valued, and absorbing cross-modal mixing into fixed input projections. Using data obtained from fabricated multilevel ReRAM macro, we mapped the high-rate event branch on CIM hardware based on uniform $128\times32$ cores. Quantizing to 8 bits causes negligible accuracy loss, while the effects of programming error can be largely recovered through VAT. Based on measured power from the fabricated 65\,nm macro, including its full analog periphery, the projected analog VMM operations consume $\approx 0.22$\,mJ per 50\,ms interval ($\approx 4.5$\,mW sustained), while the energy (power) is reduced to  $0.14$\,mJ ($2.7$\,mW) when projection to 7\,nm. The estimates assume every location updates in every interval. Since locations receiving no events require only state decay, exploiting this sparsity could further reduce power consumption. The ability to achieve continuous, sub-millisecond perception at milliwatt-scale power consumption makes the proposed approach attractive to applications such as autonomous driving where blind time is a safety liability and energy is a hard constraint.

%%%%%%%%%%%%%%%%%%%%%%%%%%%%
\section{Methods}
\subsection*{Dataset and evaluation protocol} \label{Dataset}

We evaluate FESSM on the DSEC-Detection benchmark~\cite{gehrig2021dsec,gehrig2024low}, a large-scale
multimodal driving dataset providing synchronized high-resolution event streams and RGB images from diverse urban environments, including daytime, nighttime, tunnel, and high-dynamic-range scenes. The detection benchmark augments DSEC with manually refined 2D bounding-box annotations for road users in the left camera view, enabling supervised learning from spatially and temporally aligned event and RGB data for two object categories, \textit{car} and \textit{pedestrian}. We follow the official training, validation, and test splits in all experiments. The provided \texttt{track\_id} annotations allow multi-object tracking to be evaluated on the same sequences using a tracking-by-detection framework, without a separate tracking dataset. Event and RGB streams share a common spatial grid, with raw frames cropped to remove non-road regions and downsampled by a factor of two, resulting in a resolution of $320\times215$ for both modalities.

\paragraph{Detection.}
Detection accuracy is reported as mean average precision (mAP) averaged over IoU thresholds from $0.50$ to $0.95$ in steps of $0.05$, following common practice. Because FESSM refines its predictions continuously between RGB frames, mAP is evaluated at ten offsets spanning the 50\,ms inter-frame interval ($t\in\{0.0, 5.6, 11.1, \dots, 50.0\}$\,ms). At each offset, the image branch uses the same most recent RGB frame, while the event branch has integrated all events received since that frame. The resulting curve shows how detection accuracy evolves over the inter-frame interval.

\paragraph{Tracking.} 
Detections are linked across successive intervals by solving a bipartite assignment using the Hungarian algorithm~\cite{kuhn1955hungarian} on a $1-\mathrm{IoU}$ cost matrix. Candidate matches are restricted to same-class pairs satisfying $\mathrm{IoU}\geq0.3$. Unmatched detections initialize new tracks, and tracks unmatched for more than two consecutive intervals are terminated. The tracker uses no appearance model, and no tracking-specific training or fine-tuning is performed. Detections are taken at a confidence threshold of $0.5$ with non-maximum suppression at $0.45$, and the same pipeline and thresholds are applied to the DAGr-S\,+\,ResNet-50~\cite{gehrig2024low} baseline. We report HOTA and its DetA and AssA components~\cite{luiten2020hota}, the CLEAR-MOT metrics MOTA and MOTP~\cite{bernardin2008evaluating}, and IDF1~\cite{ristani2016performance}, all computed at a matching threshold of $\mathrm{IoU}\geq0.5$.

% -------------------------------------------------------------
% 2. FESSM ARCHITECTURE
% -------------------------------------------------------------
\subsection*{FESSM architecture}\label{methods:arch}

FESSM comprises two modality-specific backbones whose representations are progressively merged in a shared latent space. The RGB image $I_{t_0}$ is processed by a VMamba backbone~\cite{liu2024vmamba}, which replaces transformer-based self-attention with two-dimensional selective state-space (SS2D) blocks, producing feature maps at $H/4$, $H/8$, and $H/16$. These features are projected to a common 64-channel width by learned $1\times1$ convolutions and serve as the image representation at each fusion scale. The image backbone is evaluated once per RGB frame. The event stream is processed by a hierarchical S52D backbone that evolves an independent temporal state at every spatial location.
 
Events falling in the interval $[t_0,t_1]$ are voxelized into
\begin{equation}
V \in \mathbb{R}^{T\times2\times H\times W},
\label{eq:voxel}
\end{equation}
where $T$ is the number of temporal bins and the two channels carry event count and polarity. A $3\times3$ convolution embeds the two voxel channels into 32 channels, followed by four S52D stages at successively coarser resolutions. The encoder stage S52D$_1$ operates at the $215\times320$ event input resolution ($H$), while stages S52D$_2$ to S52D$_4$ follow the $H/4$, $H/8$, and $H/16$ fusion interfaces. Each of these three fusion stages takes 128 input channels (64 event $+$ 64 image) and emits 64 channels. The per-pixel state dimension is $P=4$ at S52D$_1$ and $P=16$ at S52D$_2$--S52D$_4$. Every stage preserves the full $T$-step sequence, since each runs its own recurrence and therefore requires its input at every timestep. Unlike the image branch, the event branch updates continuously as events arrive, allowing the fused representation to be refined throughout the inter-frame interval rather than held static.

% -------------------------------------------------------------
% 3. EVENT BRANCH: S52D FORMULATION
% -------------------------------------------------------------

\subsection*{Event branch: S52D formulation}\label{methods:ssm}
 
The event branch models the temporal evolution at each spatial location $(x,y)$ independently using a continuous-time linear state-space system~\cite{gu2021efficiently,smith2022simplified},
 
\begin{equation}
\frac{\mathrm{d}\mathbf{h}(t)}{\mathrm{d}t} = \mathbf{\Lambda}\,\mathbf{h}(t)
+ \mathbf{B}\,\mathbf{u}(t), \qquad
\mathbf{y}(t) = \mathbf{C}\,\mathbf{h}(t),
\label{eq:ct_ssm}
\end{equation}
where $\mathbf{h}(t)\in\mathbb{R}^{P}$ is the hidden state vector at that location, $\mathbf{u}(t)$ is the event input vector, $\mathbf{\Lambda}$ is the state transition matrix, and $\mathbf{B}$ and $\mathbf{C}$ are the input and output projection matrices, respectively. The three matrices are shared across all spatial locations. The matrix $\mathbf{\Lambda}$ is real-valued and diagonal, so each state dimension evolves independently with its own decay rate.
 
\paragraph{Discretization.}
To process events over a finite interval, Eq.~\eqref{eq:ct_ssm} is discretized using a zero-order hold (ZOH) over a step $\Delta t$, giving the recurrence
 
\begin{equation}
\mathbf{h}_k = \bar{\mathbf{\Lambda}}\,\mathbf{h}_{k-1}
+ \bar{\mathbf{B}}\,\mathbf{u}_k, \qquad
\bar{\mathbf{\Lambda}} = \exp(\mathbf{\Lambda}\,\Delta t), \qquad
\bar{\mathbf{B}} = \mathbf{\Lambda}^{-1}\!\left(\exp(\mathbf{\Lambda}\,
\Delta t) - \mathbf{I}\right)\mathbf{B},
\label{eq:zoh}
\end{equation}
where $\mathbf{\Lambda}$ is the diagonal state matrix. Because $\mathbf{\Lambda}$ is diagonal, Eq.~\eqref{eq:zoh} decouples across state dimensions; the discretization is applied elementwise with a per-dimension step $\Delta t_i = s_i\,\delta$, where $s_i = \exp(\ell_i)$ is a learned time-scale for state dimension $i$, derived from a log-step parameter $\ell \in \mathbb{R}^{P}$ initialized log-uniformly. Here, $\delta = 1/T$ is the normalized duration of each of the $T$ bins spanning the interval. The effective per-dimension decay is therefore $\bar\Lambda_i = \exp(\Lambda_i\, s_i\, \delta)$. Because $\Lambda_i$ and $s_i$ enter only through their product, each state dimension has a single learned effective decay rate, with learned time-scales spanning roughly a 30--70$\times$ range across the four S52D stages of the trained compact $(P_1,P_2,P_3,P_4)=(4,16,16,16)$ model. The resulting decay factors $\{\bar\Lambda_i\}$ are thus precomputable scalars and are applied digitally in the recurrence. The $\mathbf{B}$ and $\mathbf{C}$ projections are mapped onto the analog crossbar (see Methods, `Compatibility with the analog crossbar').

\paragraph{Normalized-time formulation.}
Event timestamps are normalized by the length of the current interval before voxelization, so each bin spans a fraction $\delta=1/T$ of that interval. The discretization is therefore independent of the interval duration, and a network trained on one RGB interval can be applied to another interval setting without changing its parameters.

When inference uses a bin count other than the training value $T_{\mathrm{train}}=16$, voxel amplitudes are multiplied by $T/T_{\mathrm{train}}$. Since per-bin event counts and the ZOH gain both decrease as $1/T$, the rescaling removes that extra dependence, which would otherwise reduce the total input as $T$ increases. 
 
\paragraph{Robustness to temporal discretization.}
Because the ZOH discretization in Eq.~\eqref{eq:zoh} rescales decay and input by $\Delta t_i = s_i\delta$, the discrete recurrence approximates the continuous-time dynamics of Eq.~\eqref{eq:ct_ssm} over the interval regardless of $T$. Over $T$ bins of width $\delta=1/T$, the per-bin decay factors are 
\begin{equation}
\bar\Lambda_i^{\,T} \;=\; \big[\exp(\Lambda_i s_i \delta)\big]^T \;=\; \exp(\Lambda_i s_i\, T\delta) \;=\; \exp(\Lambda_i s_i),
\label{eq:acc_decay}
\end{equation}
since $T\delta=1$, the accumulated decay is independent of $T$. The per-bin input gain, by contrast, expands as

\begin{equation}
\bar B_i \;=\; \frac{\exp(\Lambda_i s_i \delta)-1}{\Lambda_i}\,B_i \;=\; s_i\delta\,B_i \;+\; \mathcal{O}(\delta^2)\,B_i.
\label{eq:input_gain}
\end{equation}
Combined with the $T/T_{\mathrm{train}}$ voxel rescaling introduced above, the leading terms sum over the $T$ bins to a total input contribution independent of $T$. The $\mathcal{O}(\delta^2)$ residual shrinks as $T$ grows. A coarse discretization takes a few large steps and a fine discretization takes many small ones, but both approximate the same continuous-time evolution, so the state at the end of the interval and the resulting detections remain approximately invariant to the bin count. This explains the temporal-granularity robustness reported in Results.

% -------------------------------------------------------------
% 4. REAL-VALUED DIAGONAL PARAMETERIZATION
% -------------------------------------------------------------
\subsection*{Real-valued diagonal parameterization}\label{methods:real-valued}

\paragraph{Real-valued diagonal formulation.}
The event branch adopts the real-valued state-space parameterization of Zhang et al.~\cite{zhang2026compute} for CIM execution. A modified HiPPO--LegS operator~\cite{gu2020hippo,gu2021efficiently} is constructed as a lower-triangular kernel. A rank-one correction makes this operator diagonalizable. The corrected matrix is then symmetrized by averaging with its transpose, making the eigendecomposition real and orthogonal:
 
\begin{equation}
\mathbf{S} = \mathbf{V}\,\mathbf{\Lambda}\,\mathbf{V}^{\top},
\qquad
\mathbf{\Lambda} = \mathrm{diag}(\lambda_1,\dots,\lambda_P),
\label{eq:realeig}
\end{equation}
with real eigenvalues $\lambda_i$. Only $\mathbf{\Lambda}$ is kept from the decomposition, and the recurrence operates on $\mathbf{\Lambda}$ elementwise. The input and output projections $\mathbf{B}$ and $\mathbf{C}$ are learned real-valued parameters, so the full pipeline stays real.
 
The HiPPO initialization sets a decay scale 
$\lambda_i \approx -\tfrac{1}{2}$. Multi-time-scale is provided by the learned per-dimension time-scales $s_i$. Since $\lambda_i$ and $s_i$ enter only through their product, the effective decay $\bar\Lambda_i = \exp(\lambda_i s_i \delta)$ is determined primarily by $s_i$. Trained $s_i$ values span roughly a 30--70$\times$ range across S52D stages, giving effective decay rates spanning more than an order of magnitude in memory length.

\paragraph{Compatibility with the analog crossbar.}

Keeping $\mathbf{\Lambda}$ real ensures that the state remains real-valued, therefore the inputs to the analog $\mathbf{C}$-projection crossbar are real. Each stage's output $\mathbf{y} = \mathbf{C}\mathbf{h}$ is likewise real, so the following stage's $\mathbf{B}$-projection crossbar also operates on real inputs. This approach avoids dealing with complex-valued formulation, common in SSMs such as S4~\cite{gu2021efficiently} and S5~\cite{smith2022simplified}. If needed, real and imaginary parts of complex projections can be implemented similar to signed weights~\cite{cai2019fully,aguirre2024hardware}. This would require separate mappings and recombination, increasing the number of arrays, VMM operations, and digital arithmetic for combining partial products. Real-valued diagonal parameterizations have shown competitive performance on several sequence-modeling benchmarks~\cite{gu2022parameterization}, making them a practical choice for avoiding complex-valued operations.

% -------------------------------------------------------------
% 5. MULTISCALE HIERARCHICAL FUSION
% -------------------------------------------------------------
\subsection*{Multiscale hierarchical fusion}\label{methods:fusion}
 
Fusion is performed at three scales, $s\in\{H/4, H/8, H/16\}$. Let
 
\begin{equation}
F^{(s)}_{e}\in\mathbb{R}^{T\times C_e\times H_s\times W_s},
\qquad
F^{(s)}_{i}\in\mathbb{R}^{C_i\times H_s\times W_s}
\label{eq:fusion_shapes}
\end{equation}
denote the event and image features at scale $s$. Image features are projected to a common channel width by a learned $1\times1$ convolution, $\tilde F^{(s)}_{i} = W^{(s)}F^{(s)}_{i}$, and reused at every event timestep, $\hat F^{(s)}_{i}[t]=\tilde F^{(s)}_{i}$ for all $t$, since the image remains unchanged over the interval. Group Normalization is applied independently to each modality, and the two are concatenated channel-wise,
 
\begin{equation}
F^{(s)}_{\mathrm{fusion}} = \mathrm{Concat}\!\left(
\mathrm{GN}\big(F^{(s)}_{e}\big),\;
\mathrm{GN}\big(\hat F^{(s)}_{i}\big)\right),
\label{eq:fusion}
\end{equation}
giving the input to the next S52D stage, $F^{(s)}_{\mathrm{out}} = \mathrm{S52D}\big(F^{(s)}_{\mathrm{fusion}}\big)$.
 
Pixel-wise concatenation absorbs the cross-modal fusion into the following S52D block's input projection $\mathbf{B}$, avoiding a separate cross-modal operator. The image-event fusion is fixed after training, shared across all spatial locations and weight-stationary. Cross-modal attention fusion instead computes input-dependent interactions, often with quadratic complexity in the number of spatial tokens, and cannot be implemented entirely with stationary crossbar weights~\cite{li2023sodformer,tang2025revisiting}. Because fusion precedes state propagation, image semantics enter the recurrence and are refined by incoming events throughout the interval.

% -------------------------------------------------------------
% 6. DETECTION HEAD AND DUAL-HEAD TRAINING
% -------------------------------------------------------------
\subsection*{Detection head}\label{methods:head}
 
The final feature maps from both branches at $H/8$ and $H/16$ are decoded by separate YOLOX-style detection heads~\cite{ge2021yolox}, with one head per branch at each scale, giving four heads in total. Each head produces bounding-box regression, objectness, and classification logits. Predictions are combined by logit-level fusion, $z_{\mathrm{fused}} = z_e + z_i$, followed by standard box decoding, so the two modalities are combined at the output as well as in the latent space.
 
The detection heads of the two branches are trained differently. The image logits are detached from the fused prediction, so the fused loss updates the event detection heads but not the image detection heads, which are supervised by their own loss. Gradients from the fused loss still propagate into the VMamba backbone through the image features at each hierarchical fusion stage. The event heads are therefore trained to provide residual corrections to the image predictions. For comparison, we train a single-head configuration that retains the same latent-space RGB--event fusion but uses only the detection heads on event branch for prediction. Without logit-level fusion, the event heads are trained to generate complete detections from the fused representations. Both configurations are evaluated in Results.

% -------------------------------------------------------------
% 7. TRAINING PROCEDURE
% -------------------------------------------------------------
\subsection*{Training procedure}\label{methods:training}
 
FESSM is trained in two stages on NVIDIA A40 GPU. In the first stage, a VMamba-Tiny backbone is initialized from a COCO-pretrained Mask R-CNN VMamba checkpoint~\cite{liu2024vmamba}. The final $H/32$ stage is dropped, keeping features at $H/4$, $H/8$, and $H/16$. The backbone is trained with the image detection heads on the RGB stream alone. This provides a warm start for the fused model. The image-only baseline reported in Results is this branch evaluated without events. We use AdamW with learning rate $2\times10^{-4}$ scaled by batch size as $2\times10^{-4}\sqrt{B/64}$ ($B=48$), weight decay $10^{-5}$, and value-based gradient clipping at $0.1$. Training runs for 30 epochs with a cosine learning-rate schedule that decays to a minimum ratio of $0.05$.
 
In the second stage, the full FESSM model, including event branch, hierarchical fusion, and event detection heads, is trained end-to-end using the YOLOX detection loss~\cite{ge2021yolox}. The image branch is initialized from the stage-1 checkpoint, and the event heads' final prediction layers are zero-initialized so that fused predictions initially match the image branch. The loss is applied separately to the image and fused predictions, without additional consistency or distillation losses between branches. Loss propagation follows the asymmetric scheme described in Methods, `Detection head'. Stage 2 retains the optimizer, weight decay, gradient clipping, schedule, and epoch count of stage 1, with $B=32$.
 
Both stages use mixed-precision training. Checkpoints and evaluation use an exponential moving average of the weights. Event voxelization uses $T=16$ bins over each sample's inter-frame interval. Training applies standard detection augmentations jointly to the image, events, and boxes: horizontal flip ($p=0.5$), random crop ($p=0.2$), random zoom up to $1.5\times$, and random translation of $0.1$. All experiments use a fixed random seed (42), and results are reported from a single training run per configuration.

% --------------------------------------------------------------
% 8. CIM MAPPING AND PER-STAGE ARITHMETIC   (INT=8 )
% --------------------------------------------------------------
\subsection*{CIM mapping and per-stage arithmetic}\label{methods:cim}

All hardware figures in Results are derived from Supplementary Table~\ref{tab:cim_mapping} and the measured characteristics of the 65\,nm ReRAM macro of Correll et al.~\cite{correll20258}, summarized in Supplementary Table~\ref{tab:case2_macro}. Since each ReRAM cell stores 4-bits, each INT8 weight occupies two physical columns, with signed conductances $G^{+}/G^{-}$ placed on separate rows of the same columns rather than on additional columns. This signed-row scheme preserves the column organization of the source macro and would require future circuit-level validation.

The crossbar mapping uses uniform $128\times32$ cores. The encoder input projection $\mathbf{B}_1$ ($32\to4$) occupies a $64\times8$ region of one core; because it serves the full-resolution grid, it is replicated across four macros, each processing one quarter of the spatial positions in parallel. Since its output projection $\mathbf{C}_1$ ($4\to64$) is small, it is assumed to run digitally. Each further stage maps $\mathbf{B}$ ($128\to16$) onto two macros in parallel and $\mathbf{C}$ ($16\to64$) onto one macro evaluated in four serial chunks, giving $4 + 3\times2 + 3\times1 = 13$ analog macros in total.
 
The required compute scales with spatial resolution. Therefore, due to the discretization invariance (Methods, `Robustness to temporal discretization'), we adopt $T=8$ timesteps per 50\,ms interval for CIM operation. Each pixel activates its stage's macros once per timestep, giving $\approx 8.3\times10^{5}$ analog VMM operations in total, dominated by the full-resolution encoder stage. The state is sized by the same geometry: the event encoder maintains $\approx 2.8\times10^{5}$ state values in S52D$_1$ and $\approx 3.7\times10^{5}$ across all four stages, corresponding to $\approx 0.4$\,MB of digital memory at INT8. The additional arithmetic for updating the digital states is small compared with the projection VMMs: each stage requires only 4 state multiplications per pixel-timestep in S52D$_1$ and 16 in S52D$_2$--S52D$_4$. Group normalization, state-update arithmetic, state-memory access energy, and control and scheduling are excluded from these estimates, which are therefore reported as feasibility estimates rather than measured system-level efficiency.

The latency estimate accounts for the active crossbar region and for bin-level pipelining. A complete-core VMM requires 574.7\,ns, whereas $\mathbf{B}_1$ ($64\times8$ active) requires a single column-bank service of 287.35\,ns; the deeper stages use parallel $\mathbf{B}$ projections and four serial $\mathbf{C}$-projection chunks. With $\mathbf{B}_1$ replicated across four macros, no macro is occupied for more than $\approx 5.2$\,ms per timestep, below the 6.25\,ms bin period at $T=8$, so successive bins pipeline through the hardware. The resulting estimated per-bin analog-projection pipeline latency is $\approx 15$\,ms at 65\,nm and $\approx 10$\,ms at 7\,nm (Supplementary Table~\ref{tab:node_scaling}).

% -------------------------------------------------------------------
% 8b. BLOCK-AWARE CIM mapping and per-stage arithmetic
% -------------------------------------------------------------------
The scaled energy consumption in Supplementary Table~\ref{tab:node_scaling} is estimated from the 65\,nm workload energy, $E_{65} \approx 0.22$\,mJ per inter-frame interval, using a block-aware scaling model. The macro's energy is distributed across the TIA (37.9\%), level shifters (33.5\%), ADC (27.1\%), and ReRAM array (1.5\%)~\cite{correll20258}. Each block is scaled according to its circuit characteristics. Digital energy follows the $CV^{2}$ scaling factor $f_D(n)$ from DeepScaleTool~\cite{sarangi2021deepscaletool}. TIA and level shifters maintain their active power, with energy reductions determined by the analog duty factor $f_A(n)$, representing the fraction of baseline service time during which they remain active. ReRAM read energy is held constant since the memory process is assumed to be unchanged. The ADC is modeled as a 75/25 analog/digital mixed block, consistent with ADC efficiency scaling more slowly than digital logic~\cite{murmann2026adc}. For CMOS node $n$,
 
\begin{equation}
E_{\mathrm{bin}}(n) = \big(E_{\mathrm{TIA}} + E_{\mathrm{LS}}\big)\,f_A(n) + E_{\mathrm{ADC}}\big[0.75\,f_A(n) + 0.25\,f_D(n)\big] + E_{\mathrm{array}},
\label{eq:node_scaling}
\end{equation}
so only $\approx 7\%$ of the baseline energy follows digital scaling, explaining why the projected scaling gains saturate at smaller nodes. The duty factor is $f_A = h + (1-h)\,d$, where $d$ is the digital delay ratio and $h = 0.277$ is the non-scaling settling fraction calibrated using the 65-to-28\,nm step. We report 7\,nm as our primary scaling target, which produces $\approx 0.14$\,mJ per interval ($\approx 2.7$\,mW sustained). Scaling to smaller nodes is not considered, as the additional energy gains are unlikely to justify the increased fabrication cost.

% -------------------------------------------------------------------
% 9. QUANTIZATION-AWARE TRAINING
% -------------------------------------------------------------------
\subsection*{Quantization-aware training}\label{methods:QAT}
 
The crossbar operations, including the $\mathbf{B}$ and $\mathbf{C}$ projections of all four S52D stages and the input embedding, are quantized to 8-bit integers using quantization-aware training~\cite{jacob2018quantization,meng2025noise}. Weights and activations are fake-quantized during the forward pass, while gradients propagate in full precision. The image branch, detection heads, and the SSM states remain in floating point. The state update is excluded from the quantization because the per-dimension state decay factors $\bar\Lambda_i$ are applied outside the crossbar VMMs. Quantization preserves detection accuracy (Fig.~\ref{fig:CIM}a), and the quantized INT8 model forms the basis for the hardware mapping described above.

% ----------------------------------------------------------
% 10. CONVERTER NOISE MODELLING
% ----------------------------------------------------------
\subsection*{Converter noise modeling}\label{methods:noise}
 
We model converter noise using the measured 42.8\,dB MAC signal-to-noise ratio from the measured macro data~\cite{correll20258}, corresponding to an output noise standard deviation of $\sigma \approx 0.65$ least significant bits (LSB) over the 8-bit ADC range. This figure captures the combined noise of the ADC, amplifier, and ReRAM array. To account for this effect, noise is injected at the $\mathbf{B}$ and $\mathbf{C}$ projections of each S52D stage. Although $\mathbf{C}_1$ is computed digitally in the final hardware mapping, it is included in the noise sweep for completeness, so the reported figures give an upper bound on the sensitivity of the full event branch to converter noise. Each projection output is quantized to the converter range, perturbed by an independent Gaussian sample $\mathcal{N}(0,\sigma^{2})$ in LSB, and re-quantized. We evaluate five noise realizations against a noise-free control ($\sigma=0$) at the measured level ($1\times$) and at $0.5\times$, $2\times$, and $4\times$ to assess sensitivity.
 
Detection accuracy remains nearly unchanged at the measured noise level, varying by only $\approx 0.3$\,mAP even at four times that level (Supplementary Table~\ref{tab:cim_noise}), indicating that converter noise is not a major limitation for the CIM mapping. 
 
% ----------------------------------------------------------
% 11. WEIGHT-PROGRAMMING NOISE MODELLING
% ----------------------------------------------------------
\subsection*{Weight-programming variation modeling}\label{methods:weight_noise}
 
Analog weights are stored as device conductances, which cannot be programmed to their exact target values, and small residual errors remain even after a write-verify procedure. Unlike converter noise, this error is fixed once a chip is programmed, so it affects the mapped weights throughout inference rather than varying across reads. We therefore model it as a static perturbation of the mapped weights and report the variation across independent programming processes, each representing a possible physical chip.
 
Variation is applied only to the projection weights: the $\mathbf{B}$ and $\mathbf{C}$ projections of all four S52D stages. The image branch, detection heads, and digital state updates are in digital domain and are assumed to be unaffected. Since each INT8 weight is represented by 4 cells, an independent Gaussian error is added to each physical cell in current space, based on the measured characteristics of the source macro. The per-cell standard deviation is set from the programming error reported for the source macro, $\sigma_{\mathrm{cell}} = \sigma_{\mathrm{fs}}\,\times\,8$ code units, with $\sigma_{\mathrm{fs}} = 0.1015$ of full-scale cell current~\cite{correll20258}, or approximately 10\%. This error is measured after write-verify and therefore reflects the level overlap characteristic of multilevel ReRAM rather than an idealized device.
 
Evaluation follows the protocol of the previous subsection, with five independent realizations per noise level, reported as mean and standard deviation, against a noise-free control obtained by passing the same weights through the identical quantization with $\sigma=0$. The measured device level is denoted as $1\times$, and the sweep covers $0.5\times$ to $4\times$. Levels above $2\times$ exceed the spacing between adjacent multilevel states and therefore fall beyond achievable device operation. They are included for completeness and to highlight the failure mode. Compared to converter noise, programming error has a much greater impact. At the measured device level, accuracy at $t=50$\,ms drops from 48.60 to $43.0\pm 4.1$\,mAP across five programming realizations, and to $13.2\pm 8.9$\,mAP at $4\times$ the measured device variations (Fig.~\ref{fig:CIM}a).

% -------------------------------------------------------------------
% 12. VARIATION-AWARE FINE-TUNING
% -------------------------------------------------------------------
\subsection*{Variation-aware training}\label{methods:vat}

To recover the accuracy lost due to programming error, we apply variation-aware training (VAT) which injects the same programming noise into the weights during training so the optimizer sees perturbed weights and learns to tolerate them~\cite{liu2015vortex,joshi2020accurate,meng2025noise}. Starting from the INT8 checkpoint, we fine-tune a VAT model for each evaluated noise level by applying matching $\sigma$ to the crossbar-mapped projections. The forward and backward passes use the perturbed weights, while the optimizer updates the unperturbed ones, so that the model is optimized for a neighbourhood of the weight space rather than a single point. Fine-tuning runs for 5 epochs using AdamW. The fine-tuned model is then evaluated on the test split with the protocol above.
 
With matched training (train $=$ test $\sigma$), VAT at the device level variations effectively raises accuracy at $t=50$\,ms from $43.0\pm 4.1$ to $44.9\pm 1.3$\,mAP, about 3.7\,mAP below the noise-free model. The benefit of VAT grows with the programming variations. A VAT model trained and tested at $4\times$ the device level still reaches $39.5\pm 1.1$\,mAP, where the unmitigated model collapses (see Fig.~\ref{fig:CIM}a and Supplementary Table~\ref{tab:vat_noise}).

% \section*{Acknowledgment}
% We thank S. Kim, M. Hu and Dr. J. Foresi for valuable discussions and comments.

% \section*{Funding}
% This work was supported in part by the National Science Foundation through Awards 2413293 and 2617391, and by the Michigan Semiconductor Talent and Technologies for Automotive Research program.

% \section*{Author information}
%\subsubsection*{Contributions}
% E.Y.-J.L. and W.D.L conceived the initial idea. E.Y.-J.L., S.H.L., X.Z. performed the experiments and analysis and prepared the first draft of the manuscript. All authors contributed to writing, reviewing and revising of the manuscript.

\clearpage          % flush all pending main-text floats here
\FloatBarrier
\bibliography{reference}
\clearpage

\setcounter{page}{1}
\setcounter{section}{0}
\setcounter{figure}{0}
\setcounter{table}{0}
\setcounter{equation}{0}

\appendix
% Nature-style Supplementary numbering
\renewcommand{\tablename}{Supplementary Table}
\renewcommand{\thetable}{S\arabic{table}}
\setcounter{table}{0}

\renewcommand{\figurename}{Supplementary Figure}
\renewcommand{\thefigure}{S\arabic{figure}}
\setcounter{figure}{0}

\section*{Supplementary Information}

% ---------- SUPP. Table 1: extended CLEAR-MOT / identity breakdown ----------
\begin{table}[h]
\centering
\caption{Extended CLEAR-MOT and ID metrics (IDP/IDR) breakdown on the
DSEC-Detection testset, both methods at conf$=0.5$/NMS$=0.45$.
MT/PT/ML denote mostly tracked, partially tracked, and mostly lost
ground-truth trajectories (664 total). At matched detection thresholds
and slightly higher precision (90.3\% vs.\ 89.1\%), FESSM achieves
higher box-level recall (78.5\% vs.\ 68.5\%) and recovers more
ground-truth trajectories (MT 306 vs.\ 218; ML 204 vs.\ 264), at the
cost of more identity switches (256 vs.\ 204), consistent with its
larger pool of correctly detected objects available for potential
identity confusion.}
\label{stab:mot_detail}
\begin{tabular}{lccccccccc}
\toprule
Method & IDP$\uparrow$ & IDR$\uparrow$ & Prec.$\uparrow$ & Rcll$\uparrow$
& IDSW$\downarrow$ & Frag$\downarrow$ & MT$\uparrow$ & PT & ML$\downarrow$\\
\midrule
DAGr-S+ResNet50~\cite{gehrig2024low} & 82.5 & 63.4 & 89.1 & 68.5 & 204 & 504 & 218 & 182 & 264\\
\textbf{FESSM (ours)} & \textbf{83.7} & \textbf{72.7} & \textbf{90.3} & \textbf{78.5} & 256 & \textbf{480} & \textbf{306} & 154 & \textbf{204}\\
\bottomrule
\end{tabular}
\end{table}

% ---------- SUPP. Table 2: merged per-sequence comparison ------

\begin{table}[h]
\centering
\caption{Per-sequence MOT on the DSEC-Detection
testset, FESSM versus the DAGr-S+ResNet50~\cite{gehrig2024low} baseline
under the identical tracking-by-detection pipeline
(conf$=0.5$/NMS$=0.45$). D = DAGr-S+ResNet50, F = FESSM (ours). FESSM
improves on every sequence and every metric.}
\label{stab:per_sequence}
\begin{tabular}{lcccccccc}
\toprule
& \multicolumn{2}{c}{HOTA$\uparrow$} & \multicolumn{2}{c}{MOTA$\uparrow$}
& \multicolumn{2}{c}{IDF1$\uparrow$} & \multicolumn{2}{c}{Rcll$\uparrow$}\\
\cmidrule(lr){2-3}\cmidrule(lr){4-5}\cmidrule(lr){6-7}\cmidrule(lr){8-9}
Sequence & D & F & D & F & D & F & D & F\\
\midrule
interlaken\_00\_a   & 75.57 & \textbf{77.10} & 95.30 & \textbf{96.17} & 97.48 & \textbf{97.92} & 96.75 & \textbf{97.04}\\
interlaken\_00\_b   & 59.23 & \textbf{68.17} & 84.02 & \textbf{87.92} & 76.09 & \textbf{85.41} & 86.65 & \textbf{91.83}\\
interlaken\_01\_a   & 32.85 & \textbf{47.81} & 28.16 & \textbf{50.00} & 45.52 & \textbf{59.83} & 33.97 & \textbf{58.67}\\
thun\_01\_a         & 55.62 & \textbf{60.58} & 69.02 & \textbf{74.94} & 74.10 & \textbf{78.14} & 76.99 & \textbf{83.14}\\
thun\_01\_b         & 69.47 & \textbf{73.39} & 73.81 & \textbf{82.16} & 85.61 & \textbf{90.39} & 82.73 & \textbf{87.41}\\
thun\_02\_a         & 54.94 & \textbf{60.95} & 51.45 & \textbf{62.90} & 65.20 & \textbf{72.41} & 62.36 & \textbf{73.99}\\
zurich\_city\_12\_a & 58.28 & \textbf{63.79} & 63.76 & \textbf{69.45} & 74.05 & \textbf{78.78} & 72.88 & \textbf{79.45}\\
zurich\_city\_13\_a & 62.21 & \textbf{62.34} & 57.48 & \textbf{64.47} & 74.78 & \textbf{79.38} & 66.21 & \textbf{73.30}\\
zurich\_city\_13\_b & 65.54 & \textbf{70.69} & 78.43 & \textbf{83.77} & 86.31 & \textbf{89.95} & 83.67 & \textbf{87.80}\\
zurich\_city\_14\_a & 56.29 & \textbf{67.38} & 62.02 & \textbf{79.49} & 76.74 & \textbf{85.53} & 66.83 & \textbf{85.57}\\
zurich\_city\_14\_b & 70.27 & \textbf{73.29} & 71.12 & \textbf{78.62} & 83.38 & \textbf{87.47} & 75.04 & \textbf{82.20}\\
zurich\_city\_14\_c & 61.17 & \textbf{72.14} & 71.76 & \textbf{80.18} & 78.37 & \textbf{88.40} & 81.69 & \textbf{88.40}\\
zurich\_city\_15\_a & 58.96 & \textbf{64.64} & 66.46 & \textbf{73.85} & 77.14 & \textbf{79.91} & 76.44 & \textbf{84.57}\\
\midrule
Overall & 57.89 & \textbf{63.94} & 59.50 & \textbf{69.35} & 71.73 & \textbf{77.81} & 68.47 & \textbf{78.49}\\
\bottomrule
\end{tabular}
\end{table}

%%%%%%%%%%%% non-selective image branch %%%%%%%%%%%%%
\begin{table}[h]
\centering
\caption{Non-selective image branch. Ablation replacing the image branch's selective SS2D scan with a fixed, non-selective S5 scan of the same architecture, evaluated under the identical fusion configuration and inter-frame setup as FESSM. This drops $\approx 8$\,mAP across the interval, motivating keeping VMamba on RGB and putting only the event branch on CIM.}
\label{stab:nonselective}
\begin{tabular}{lccc}
\toprule
Image branch & 0\,ms & Max & 50\,ms\\
\midrule
Selective SS2D scan (VMamba) & \textbf{51.87} & \textbf{51.87} & \textbf{49.00}\\
Non-selective S5 scan        & 43.67 & 43.92 & 40.96\\
\bottomrule
\end{tabular}
\end{table}
%%%%%%%%%%%%%%

%%%%%%%%%%%%%%%%%%%% tab:cim_mapping
\begin{table}[h]
\caption{Per-stage mapping of the FESSM event branch onto CIM hardware, using uniform $128\times32$ ReRAM macros (Supplementary Table~\ref{tab:case2_macro}). Macro counts reflect the projection dimensions and the parallelism required to sustain the bin throughput; state values scale with spatial resolution, while VMM operations are reported per 50\,ms interval at $T=8$ timesteps. $^{\dagger}$The encoder output projection $\mathbf{C}_1$ is small and is computed on a digital datapath rather than on a crossbar, so it holds no analog macro. $^{\ddagger}$The encoder input projection $\mathbf{B}_1$ is replicated across four macros, each serving one quarter of the $215\times320$ grid, so that every macro completes its share of a timestep within the 6.25\,ms bin period at $T=8$ and successive bins can be pipelined (Supplementary Table~\ref{tab:node_scaling}).}
\label{tab:cim_mapping}
\begin{tabular}{lccccrr}
\toprule
Stage & In ch & $P$ & Grid & Macros ($\mathbf{B}$\,/\,$\mathbf{C}$) & State values & VMM ops\\
\midrule
S52D$_1$ (encoder) & 32  & 4  & $215\times320$ & 4$^{\ddagger}$ / --$^{\dagger}$ & $2.75\times10^{5}$ & $5.50\times10^{5}$\\
S52D$_2$ ($H/4$)   & 128 & 16 & $56\times80$   & 2 / 1 & $7.17\times10^{4}$ & $2.15\times10^{5}$\\
S52D$_3$ ($H/8$)   & 128 & 16 & $28\times40$   & 2 / 1 & $1.79\times10^{4}$ & $5.38\times10^{4}$\\
S52D$_4$ ($H/16$)  & 128 & 16 & $14\times20$   & 2 / 1 & $4.48\times10^{3}$ & $1.34\times10^{4}$\\
\midrule
Total & --- & --- & --- & $4+6+3=\textbf{13}$ & $\mathbf{3.69\times10^{5}}$ & $\mathbf{8.33\times10^{5}}$\\
\bottomrule
\end{tabular}

\end{table}
 
%%%%%%%%%%%%%%%%%%%%%%%%%%%

%%%%%%%%%%%%% CIM Noise Sweep %%%%%%%%%%%
\begin{table}[h]
\caption{Detection accuracy of the INT8 event branch under injected
converter noise. $\sigma_0=0.65$\,LSB is the level measured on the
source macro (42.8\,dB MAC SNR over the 8-bit output range); the
noise-free control applies the identical output quantization with
$\sigma=0$. Mean $\pm$ s.d.\ over five noise realizations.}
\label{tab:cim_noise}
\begin{tabular}{lccc}
\toprule
Noise level & $\sigma$ (LSB) & mAP ($t=0$\,ms) & mAP ($t=50$\,ms)\\
\midrule
Quant-only ($\sigma=0$) & 0     & 51.76          & 48.60\\
$0.5\times\sigma_0$     & 0.325 & $51.75\pm0.02$ & $48.60\pm0.01$\\
$1\times\sigma_0$ (measured) & 0.650 & $51.75\pm0.02$ & $48.57\pm0.01$\\
$2\times\sigma_0$       & 1.300 & $51.75\pm0.02$ & $48.52\pm0.03$\\
$4\times\sigma_0$       & 2.600 & $51.74\pm0.04$ & $48.33\pm0.03$\\
\bottomrule
\end{tabular}
\end{table}

%%%%%%%%%%%%%%%%%%%

%%%%%%%%%%%%% Programming-noise / VAT sweep %%%%%%%%%%%
\begin{table}[h]
\caption{Detection accuracy of the INT8 event branch under ReRAM
weight-programming noise, without and with variation-aware training
(VAT). The measured device level ($1\times$) corresponds to a per-cell
programming error of $\sigma_{\mathrm{fs}} = 0.1015$ of full-scale cell
current~\cite{correll20258}; levels of $2\times$ and above lie beyond
normal device operation. mAP at $t=50$\,ms, mean $\pm$ s.d.\ over five
programming realizations; each VAT model is fine-tuned at its evaluated
noise level.}
\label{tab:vat_noise}
\begin{tabular}{lccc}
\toprule
Noise level & INT8 & INT8 $+$ VAT & Gap\\
\midrule
$0.5\times$ & $47.29\pm 1.68$ & $47.40\pm 1.13$ & $+0.1$\\
$1\times$ (measured) & $43.04\pm 4.12$ & $44.87\pm 1.33$ & $+1.8$\\
$2\times$ & $32.09\pm 10.76$ & $42.71\pm 1.44$ & $+10.6$\\
$4\times$ & $13.23\pm 8.94$ & $39.53\pm 1.06$ & $+26.3$\\
\bottomrule
\end{tabular}
\end{table}

%%%%%%%%%%%%%%%%%%%

%%%%%%%%%%%%%%%%%%% macro parameters  %%%%%%%%%%
\begin{table}[h]
\centering

\caption{Per-macro parameters used for hardware estimation. The source column represents the measured 65\,nm bit-serial ReRAM macro of Correll et al.~\cite{correll20258}; the INT8 column represents our mapping, with signed weights stored in separate positive/negative rows and 8-bit magnitudes occupying two physical columns. Energy per VMM is calculated as active power $\times$ VMM latency, consistent with Supplementary Table~\ref{tab:node_scaling}. The INT8 core halves the source macro's row and column dimensions, reducing the array and periphery accordingly. A full $128\times32$ VMM takes 574.7\,ns (two column-bank services). The $\mathbf{B}_1$ projection ($64\times8$ active) uses one service (287.35\,ns), while each $32\times32$ chunk of $\mathbf{C}_{2\text{--}4}$ uses two services but also takes 287.35\,ns with 2-bit-per-cycle inputs, halving the input cycles (Methods, `CIM mapping and per-stage arithmetic').}

\label{tab:case2_macro}
\small
\setlength{\tabcolsep}{4pt}
\begin{tabular}{lll}
\toprule
Metric & Source macro ($256\times64$) & This work ($128\times32$) \\
\midrule
Signed-weight mapping  & differential columns & $G^{+}/G^{-}$ rows; 2 cols/weight \\
TIA/ADC channels                 & 32 / 32 & 16 / 16 \\
Row DACs / WL DACs               & 256 / 1 & 128 / 1 \\
Complete-VMM latency             & 574.7\,ns (1.74\,MVMM/s) & 574.7\,ns (1.74\,MVMM/s) \\
Energy per full-core VMM & 1.59\,nJ & $\approx$0.76\,nJ \\
Full-core active power   & 2.76\,mW & $\approx$1.32\,mW \\
MAC signal-to-noise ratio & \multicolumn{2}{l}{42.8\,dB (ENOB $\approx$6.8; $\sigma \approx 0.65$\,LSB derived)} \\
Programming error $\sigma_{\mathrm{fs}}$ & \multicolumn{2}{l}{0.1015 of full-scale cell current} \\
Power split (TIA / LS / ADC / array) & \multicolumn{2}{l}{37.9 / 33.5 / 27.1 / 1.5\,\%} \\
\bottomrule
\end{tabular}

\end{table}

%%%%%%%%%%%%%%%%%%%% tab:node_scaling
\begin{table}[h]

\caption{Block-aware scaling of analog-projection energy to advanced CMOS nodes, following Eq.~\eqref{eq:node_scaling}. $f_D$ and $f_A$ denote digital- and analog-energy scaling factors relative to 65\,nm; $E_{\mathrm{bin}}$ is the analog energy per $T$-bin. Window energy and sustained power (workload-averaged, not instantaneous) are reported per 50\,ms interval ($T=8$). Per-bin latency is the estimated analog-projection pipeline service time per timestep, excluding digital and memory-access overhead. With four $\mathbf{B}_1$ replicas (Supplementary Table~\ref{tab:cim_mapping}), all macros complete their workload within $\approx 5.2$\,ms, below the 6.25\,ms bin period, allowing successive bins to pipeline without multiplying latency by $T$. Advanced-node timing scales with $f_A$. Only the CMOS periphery is scaled; ReRAM process and read energy remain fixed, and the digital $\mathbf{C}_1$ projection is excluded. Advanced-node results are analytical projections.}

\label{tab:node_scaling}
\begin{tabular}{ccccccc}
\toprule
Node & $f_D$ & $f_A$ & $E_{\mathrm{bin}}$ & Window energy & Sustained power & Per-bin latency\\
(nm) &       &       & ($\mu$J)           & (mJ)          & (mW)            & (ms)\\
\midrule
65 & 1.0000 & 1.000 & 28.06 & 0.2245 & 4.49 & 15.08\\
28 & 0.3700 & 0.762 & 20.55 & 0.1644 & 3.29 & 11.49\\
7  & 0.1100 & 0.647 & 17.02 & 0.1362 & 2.72 & 9.76\\
\bottomrule
\end{tabular}

\end{table}

\end{document}